\documentclass[10pt]{article}
\usepackage{arxiv}
\usepackage[T1]{fontenc}
\usepackage{graphicx,microtype}
\usepackage[numbers,sort&compress]{natbib}
\usepackage{amssymb}
\usepackage{amsmath}

\usepackage{amsthm}
\usepackage{booktabs}
\usepackage{multirow}
\usepackage{pifont}
\usepackage{makecell}
\usepackage{algorithm}
\usepackage{algorithmic}
\usepackage{float}
\usepackage{placeins}
\usepackage{xcolor}
\usepackage[hidelinks]{hyperref}

\newtheorem{proposition}{Proposition}
\newtheorem{corollary}[proposition]{Corollary}

\renewcommand{\shorttitle}{\small Spiking Integrated Diffusion Distillation}
\title{Spiking Integrated Diffusion Distillation with Memory Consolidation Enhancement}
\hypersetup{pdftitle={Spiking Integrated Diffusion Distillation with Memory Consolidation Enhancement},pdfauthor={Linghao Feng, Yinqian Sun, Qian Zhang, FeiFei Zhao, Yi Zeng}}
\author{\begin{minipage}{0.95\textwidth}\centering
\bfseries Linghao Feng$^{1,2,\dagger}$\quad Yinqian Sun$^{1,\dagger}$\quad Qian Zhang$^{1}$\quad
FeiFei Zhao$^{1,*}$\quad Yi Zeng$^{4,5,1,3}$\\[5pt]
\normalfont\small
$^1$Brain-inspired Cognitive Intelligence Lab, Institute of Automation,\\
Chinese Academy of Sciences, Beijing, China\\
$^2$School of Future Technology, University of Chinese Academy of Sciences, China\\
$^3$Beijing Key Laboratory of Safe AI and Superalignment\\
$^4$Gaoling School of AI, Renmin University of China\\
$^5$Beijing Institute of AI Safety and Governance (Beijing-AISI)\\[4pt]
$^\dagger$Equal contribution.\qquad $^*$Corresponding authors.\\[2pt]
\texttt{fenglinghao2022@ia.ac.cn}\qquad\texttt{yi.zeng@ruc.edu.cn}
\end{minipage}}
\date{}
\begin{document}
\raggedbottom
\maketitle
\begin{abstract}
  Spiking mechanisms are a fundamental property of biological neurons, and they differ substantially from the continuous activation functions adopted in modern deep learning paradigms. In this work, we explore the effectiveness of incorporating spiking mechanisms into diffusion distillation, which aims to accelerate diffusion sampling by reducing the number of denoising steps. 
  To this end, we design a Dual-Compartment Leaky Integrate-and-Fire (DLIF) neuron model that integrates a discrete spiking pathway with a continuous activation pathway, thereby unifying event-driven dynamics with continuous activation to facilitate diffusion distillation. 
  Inspired by the analogy between teacher-student distillation and memory consolidation of hippocampus, we introduce a replay-driven distillation strategy to further enhance spiking diffusion distillation.
  We theoretically show that the spiking mechanism enhances the generalization and robustness, and further establish how it benefits the replay process at the macro level.
  Experimental results demonstrate the effectiveness of both the spiking mechanism and the replay strategy for diffusion distillation. Compared with existing diffusion acceleration methods and spiking-based diffusion paradigms, our approach achieves a superior trade-off among sampling efficiency, computational cost, and generation quality.
  Code is available at {\color{blue}\url{https://github.com/Caelum2000/sdifftill}}.
\end{abstract}

\keywords{diffusion distillation \and spiking neural networks \and memory replay}

\section{Introduction} \label{sec:introd}
Spiking activity is a fundamental mechanism underlying biological neural computation and synaptic plasticity~\cite{munakata2004hebbian,dan2004spike}, in sharp contrast to the continuous activation functions~\cite{apicella2021survey} used in modern deep learning. Rather than encoding information through continuous activations, biological neurons communicate via discrete spikes whose temporal dynamics—including firing rates, spike timing, and inter-spike intervals—carry rich information~\cite{gerstner2002spiking}. Inspired by these principles, spiking mechanisms have been integrated into deep learning, giving rise to Spiking Neural Networks (SNNs).

Existing studies on spiking generative models have primarily emphasized the biological plausibility of spiking neurons and the energy efficiency enabled by sparse, event-driven computation. Beyond these commonly discussed advantages, the spiking mechanism itself also offers potential benefits in terms of generalization and robustness. A growing body of work has reported improved robustness or generalization of SNNs in settings such as adversarial vision tasks~\cite{ding2025neuromorphic}, reinforcement learning~\cite{patel2019improved}, and robotic control~\cite{mondorf2022spiking}. The underlying intuition can be summarized from two perspectives. First, the sparse nature of spike-based signaling encourages the selective activation of salient temporal events~\cite{dillon2025anomaly} and restricts computation to reduced, task-relevant pathways, playing a role analogous to sparsity-inducing regularization. Second, the discrete and temporally accumulated dynamics of spiking neurons can be viewed as a coarse approximation of continuous-valued representations, implicitly injecting structured stochasticity into the learning process. This mechanism can enhance tolerance to perturbations and noise, thereby improving robustness under distribution shifts. These observations motivate us to investigate how the robustness and generalization properties of spiking mechanisms can be systematically leveraged in generative modeling. 

In parallel, diffusion models~\cite{ho2020denoising} have emerged as a dominant paradigm for high-fidelity probabilistic generation, but their slow inference due to many iterative denoising steps has motivated diffusion distillation~\cite{luo2023comprehensive}, which compresses a pretrained teacher into an efficient student by aligning its reduced-step denoising process with intermediate trajectories extracted from the teacher.
Crucially, diffusion distillation requires the student to retain a compact yet expressive representation of the teacher’s generative knowledge that remains effective despite reduced model capacity and fewer denoising steps. Such a requirement inherently emphasizes generalization and robustness under constrained inference dynamics. 
This objective aligns naturally with spiking mechanisms, whose sparse, event-driven, and temporally discrete activations introduce implicit regularization, thereby enhancing generalization and adversarial robustness.

Motivated by this observation, we investigate spiking-based designs to improve the efficiency and performance of distilled diffusion models.
We first introduce a hybrid spiking-continuous diffusion student by replacing standard activation blocks with the proposed DLIF units. The DLIF neuron explicitly combines discrete spike-based signaling with continuous activations, enabling the student to leverage the advantage of event-driven sparsity while preserving the standard score-model pretrained weights required by diffusion distillation. 
Beyond spiking dynamics, we reinterpret diffusion distillation through the lens of biological memory consolidation~\cite{baddeley2012working}, where the hippocampus transfers short-term memories to the cortex via selective replay of salient experiences. In this analogy, the teacher and student networks correspond to the hippocampus and cortex, while synthesized samples act as memory traces~\cite{richards2019deep}. This perspective motivates an importance-driven replay buffer that selectively stores and revisits teacher trajectories that are most difficult for the student to approximate. 
Through theoretical analysis, we show that DLIF achieves superior generalization and robustness over conventional ANNs on a linear toy model. We further demonstrate that DLIF enhances the effectiveness of the replay mechanism in learning important distributions. These results suggest that the microscopic spiking mechanism and the macroscopic replay process are not independent, but rather mutually reinforce each other.
In the experimental section, we first analyze the active role of the spiking pathway within the DLIF neuron through controlled comparison experiments, demonstrating its advantages over a baseline student that relies solely on continuous activations. We then investigate the effectiveness of the memory-consolidation-inspired replay buffer, showing that it improves both convergence speed and training stability during diffusion distillation. Finally, we compare the proposed framework with representative solver-based methods, diffusion distillation approaches, and spiking-based generative models. 
\begin{figure}[!htb]
  \centering
  \includegraphics[width = 0.6\linewidth]{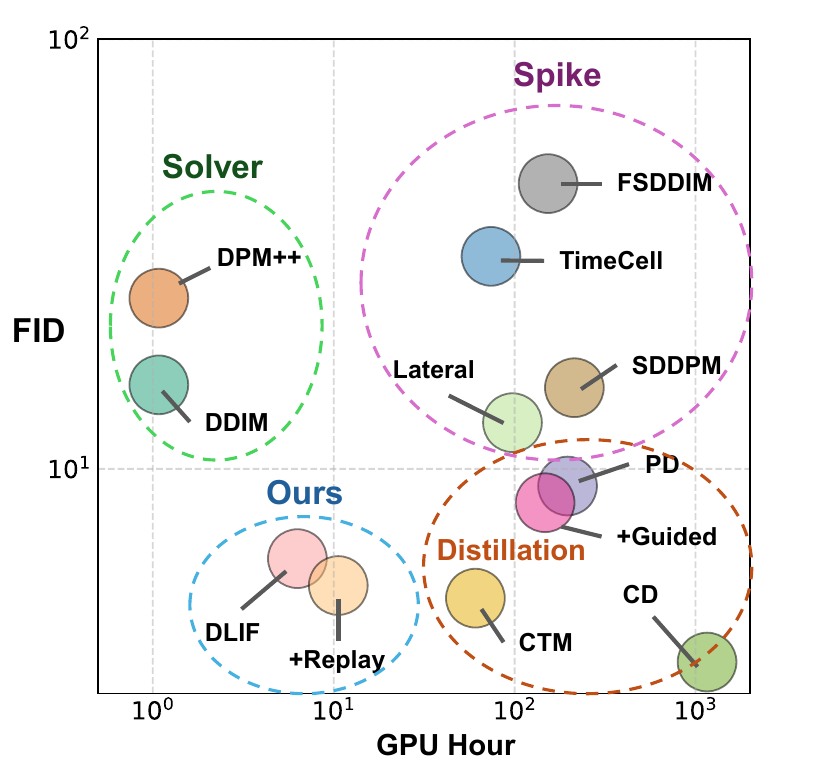}
\caption{
Trade-off between generative quality and training cost across several approaches.
}

  \label{fig:compare}
\end{figure}

Fig.~\ref{fig:compare} visualizes the quality-cost trade-off across methods, where the lower-left corner represents the most desirable region of higher generation quality and lower training cost.
As illustrated, our DLIF and Replay variants consistently occupy this favorable region, indicating a superior balance among generation quality, sampling efficiency, and training overhead compared with other approaches. A detailed comparison with these methods is presented in the experimental section.
To summarize, our contributions are as follows:
\begin{itemize}
  \item We integrate spiking dynamics into the diffusion distillation student through a hybrid spike--activation design (DLIF), improving generation quality over conventional continuous-activation students.
  \item Inspired by memory consolidation, we propose an importance-based replay buffer, further improving training stability, convergence and quality.
  \item Through theoretical analysis, we explain the effectiveness of DLIF for diffusion distillation and its complementary advantages when combined with the replay mechanism.
  \item Extensive experiments validate that our method consistently achieves a more favorable trade-off among generation quality, sampling efficiency, and training cost than related approaches.
\end{itemize}

\section{Background}\label{sec:background}

\subsection{Diffusion Models}
\label{sec:suppl_diffusion_models}

Diffusion models formulate generative modeling as a stochastic transformation between a data distribution and a tractable noise distribution through two complementary processes: a forward diffusion process and a reverse denoising process.
Design choices for the forward process, reverse process, and sampling procedure are systematically reviewed by Chang et al.~\cite{chang2026design}.
In the forward process, Gaussian noise is progressively injected into a clean sample $\mathbf{x}_0$, yielding a sequence of increasingly corrupted states.
From the perspective of SDEs~\cite{song2020score}, this process is described as
\begin{equation}
  d \mathbf{x}_t = \boldsymbol{\mu}(\mathbf{x}_t,t)\, dt + \sigma(t)\, d \mathbf{w}_t,
  \label{eq:suppl_diffusion_forward}
\end{equation}
where $\boldsymbol{\mu}$ and $\sigma$ denote the drift and diffusion coefficients, respectively, $t\in[0,T]$ is a continuous time variable, and $\mathbf{w}_t$ is a standard Brownian motion.
Starting from $\mathbf{x}_0 \sim p_{\text{data}}(x)$, the forward SDE gradually transforms the data distribution into a simple prior $p_T(x)$, typically Gaussian.
When setting $\boldsymbol{\mu}(\mathbf{x}_t,t)=\mathbf{0}$ and $\sigma(t)=\sqrt{2t}$, the reverse-time SDE has a probability flow ODE (PF-ODE) form defining the reverse process:
\begin{equation}
  d \mathbf{x}_t = -t\, \nabla_{\mathbf{x}}\log p_t(\mathbf{x}_t)\, dt.
  \label{eq:suppl_diffusion_ode}
\end{equation}
Since the score function $\nabla_{\mathbf{x}}\log p_t(\mathbf{x}_t)$ is generally intractable, it is approximated by a neural network $\mathbf{s}_\theta(\mathbf{x}_t,t)\approx \nabla_{\mathbf{x}}\log p_t(\mathbf{x}_t)$.
The parameters $\theta$ are learned via denoising score matching~\cite{vincent2011connection}:
\begin{equation}
\begin{aligned}
  \theta^{*}
  &= \arg\min_{\theta}
  \mathbb{E}_{t}\\
  &\quad
    \Bigg[
    \lambda(t)\,
    \mathbb{E}_{\mathbf{x}_0}
    \mathbb{E}_{\mathbf{x}_t|\mathbf{x}_0}
    \big\|
      \mathbf{s}_{\theta}(\mathbf{x}_t,t)
      - \nabla_{\mathbf{x}_t}\log p_t(\mathbf{x}_t|\mathbf{x}_0)
    \big\|_2^2
    \Bigg],
\end{aligned}
\end{equation}
where $\lambda(t)$ is a time-dependent weighting function.
Discretizing the reverse interval into $T_d$ steps (indices reversed so that $\mathbf{x}_1\sim\mathcal{N}(\mathbf{0},\mathbf{I})$) and applying an Euler solver yields
\begin{equation}
  \mathbf{x}_{t_d+1}
  = \mathbf{x}_{t_d}
  + \beta_{t_d}\big[\mathbf{s}_{\theta}(\mathbf{x}_{t_d},t_d)\big],
\end{equation}
where $\beta_{t_d}$ is a step-size scale factor, iteratively transforming $\mathbf{x}_1$ into a data sample $\mathbf{x}_{T_d}$.

\subsection{Diffusion Distillation}
\label{sec:suppl_diffusion_distillation}

Let $\mathbf{s}_{\theta}$ denote a pretrained teacher score network whose Euler-discretized reverse process uses $T_d$ diffusion steps and produces the teacher trajectory
\begin{equation}
  \tau
  = \{\mathbf{x}_1,\mathbf{x}_2,\ldots,\mathbf{x}_{T_d}\},
  \label{eq:suppl_teacher_trajectory}
\end{equation}
where $\mathbf{x}_1\sim\mathcal{N}(\mathbf{0},\mathbf{I})$ is the initial noise and $\mathbf{x}_{T_d}$ is the generated sample. Diffusion distillation trains a student score network $\hat{\mathbf{s}}_{\phi}$ to approximate this reverse process with a shorter trajectory
\begin{equation}
  \hat{\tau}
  = \{\hat{\mathbf{x}}_1,\hat{\mathbf{x}}_2,\ldots,
  \hat{\mathbf{x}}_{\hat{T}_d}\},
  \qquad \hat{T}_d<T_d.
  \label{eq:suppl_student_trajectory}
\end{equation}
The teacher and student start from the same noise realization, $\hat{\mathbf{x}}_1=\mathbf{x}_1$. Following SFD~\cite{zhou2024simple}, we choose $\hat{T}_d$ ordered teacher indices $\{i_1,i_2,\ldots,i_{\hat{T}_d}\}$, with $i_1=1$, and align the student state $\hat{\mathbf{x}}_{\hat{t}_d}$ with the corresponding teacher state $\mathbf{x}_{i_{\hat{t}_d}}$ at each student diffusion step $\hat{t}_d$. The resulting matched-step objective compresses the teacher's longer denoising trajectory while preserving supervision at selected intermediate states.

\subsection{Spiking Neural Networks}
\label{sec:suppl_spiking_neurons}

Spiking neural networks process information through discrete events generated by stateful neuron models. We use the standard Leaky Integrate-and-Fire (LIF) neuron~\cite{gerstner2014neuronal} as the basis of the spiking pathway. Its subthreshold membrane dynamics are
\begin{equation}
  \tau_m \frac{dV(t)}{dt}
  = -\big(V(t)-V_{\mathrm{rest}}\big)
  + R_m I_{\mathrm{syn}}(t),
  \label{eq:suppl_lif_ode}
\end{equation}
where $\tau_m$ is the membrane time constant, $V_{\mathrm{rest}}$ is the resting potential, $R_m$ is the membrane resistance, and $I_{\mathrm{syn}}(t)$ is the synaptic input current. A spike is emitted when the membrane potential reaches the threshold $V_{\mathrm{th}}$:
\begin{equation}
  S(t)=H\!\left(V(t)-V_{\mathrm{th}}\right),
  \label{eq:suppl_lif_spike}
\end{equation}
where $H(\cdot)$ is the Heaviside step function. After a spike, the membrane potential is reset to $V_{\mathrm{reset}}$.

For numerical simulation, we index the discrete spiking steps by $t_s$ and write the LIF update as
\begin{equation}
  V^{t_s+1}
  = V_{\mathrm{rest}}
  + \lambda\big(V^{t_s}-V_{\mathrm{rest}}\big)
  + R_m I_{\mathrm{syn}}^{t_s},
  \label{eq:suppl_lif_discrete}
\end{equation}
followed by spike generation and reset,
\begin{equation}
\begin{aligned}
  S^{t_s}
  &=H\!\left(V^{t_s}-V_{\mathrm{th}}\right),\\
  V^{t_s+1}
  &\leftarrow V^{t_s+1}(1-S^{t_s})
  +V_{\mathrm{reset}}S^{t_s}.
\end{aligned}
\end{equation}
Here, $\lambda\in(0,1)$ is the membrane decay factor controlling how much state is retained between adjacent spiking steps. The synaptic term can be interpreted as the external input produced by a neural-network transformation; throughout the paper we denote it by $I_x^{t_s}=R_m I_{\mathrm{syn}}^{t_s}$. Thus, $V^{t_s}$, $S^{t_s}$, and $I_x^{t_s}$ consistently denote the membrane potential, emitted spike, and external input at spiking step $t_s$, respectively.

An SNN is formed by arranging LIF neurons into layers and maintaining a separate
membrane potential for every neuron across the $T$ spiking time steps. To illustrate
the construction, consider a single-hidden-layer MLP that maps a static input
$\mathbf{x}$ to a static prediction $\hat{\mathbf{y}}$. 
For notational convenience and emphasis, we place the spiking time step in parentheses and use superscripts to denote the network layer.
The input is first converted
to a binary temporal representation by
\begin{equation}
  \bigl\{\mathbf{S}^{(0)}(t)\bigr\}_{t=1}^{T}
  = \texttt{SpikeEncoder}(\mathbf{x}),
  \label{eq:snn-encode}
\end{equation}
where $\mathbf{S}^{(0)}(t) \in \{0,1\}^{d_0}$ is the input-spike vector at time step
$t$ and $d_0$ is the input dimension. Thus, the encoder presents the static input as a sequence of discrete events;
its particular coding rule can be chosen according to the input modality without
changing the subsequent LIF computation. The superscript $(\ell)$ indexes the network
layer: $\ell=0$ denotes the encoded input, $\ell=1$ the hidden layer, and $\ell=2$
the output layer. Accordingly, $\mathbf{S}^{(1)}(t)$ and $\mathbf{S}^{(2)}(t)$ denote
the hidden- and output-layer spike vectors emitted at time step $t$, respectively;
in general, $\mathbf{S}^{(\ell)}(t) \in \{0,1\}^{d_\ell}$, where $d_\ell$ is the
number of neurons in layer $\ell$.

At each time step, spikes from one layer are converted into a synaptic input current
for the next layer. For $\ell \in \{0,1\}$, the following recurrence maps the spikes
from layer $\ell$ to the spikes of layer $\ell+1$:
\begin{align}
  \mathbf{I}^{(\ell+1)}_x(t)
    &= W^{(\ell+1)}\mathbf{S}^{(\ell)}(t) + \mathbf{b}^{(\ell+1)},
  \label{eq:snn-layer-current} \\
  \widetilde{\mathbf{V}}^{(\ell+1)}(t+1)
    &= V_{\mathrm{rest}} + \lambda\bigl(\mathbf{V}^{(\ell+1)}(t)
       - V_{\mathrm{rest}}\bigr) \nonumber \\
    &\quad + \mathbf{I}^{(\ell+1)}_x(t),
  \label{eq:snn-layer-update} \\
  \mathbf{S}^{(\ell+1)}(t+1)
    &= \mathcal{H}\!\bigl(\widetilde{\mathbf{V}}^{(\ell+1)}(t+1)
       - V_{\mathrm{th}}\bigr),
  \label{eq:snn-layer-spike} \\
  \mathbf{V}^{(\ell+1)}(t+1)
    &= \widetilde{\mathbf{V}}^{(\ell+1)}(t+1)\! 
       \bigl(1 - \mathbf{S}^{(\ell+1)}(t+1)\bigr) \nonumber \\
    &\quad + V_{\mathrm{reset}}\mathbf{S}^{(\ell+1)}(t+1).
  \label{eq:snn-layer-reset}
\end{align}
where $W^{(\ell+1)}$ and $\mathbf{b}^{(\ell+1)}$ are the weight matrix and bias vector
of layer $\ell+1$, shared across all time steps. The equations are applied
componentwise.
In particular, $\mathbf{S}^{(0)}(t)$ drives the hidden spikes
$\mathbf{S}^{(1)}(t+1)$, and $\mathbf{S}^{(1)}(t)$ drives the output spikes
$\mathbf{S}^{(2)}(t+1)$. Thus, the superscript advances by one across a synaptic
connection, while the time index advances by one across a LIF update. In particular,
the leak factor $\lambda$ preserves part of the previous membrane potential while the
new current adds evidence from the incoming spikes. When a component crosses
$V_{\mathrm{th}}$, it emits a spike according to Eq.~\eqref{eq:snn-layer-spike} and is reset
according to Eq.~\eqref{eq:snn-layer-reset}. Although
the weights are time invariant, the membrane states make the layer outputs depend on
the history of earlier spikes.

The output layer produces the spike sequence
$\{\mathbf{S}^{(2)}(t)\}_{t=1}^{T}$, which is returned to a static representation by
decoding the complete temporal sequence:
\begin{equation}
  \hat{\mathbf{y}}
  = \texttt{SpikeDecoder}\bigl(
      \mathbf{S}^{(2)}(1), \mathbf{S}^{(2)}(2), \ldots,
      \mathbf{S}^{(2)}(T)
    \bigr).
  \label{eq:snn-decode}
\end{equation}
The decoder aggregates evidence from all $T$ output-spike vectors into the desired
static prediction, such as regression values or classification logits. For example, a
rate-based decoder gives greater weight to neurons that fire frequently, whereas a
learned temporal decoder can also use spike timing. More generally, deeper SNNs repeat the same
current--LIF--spike computation at every layer, unroll it over $T$ time steps, and
reset their membrane states between independent inputs.

\section{Related Work}

\noindent \textbf{Spiking Generative Models} \; Among SNN-based studies, the work most relevant to ours focuses on spiking generative models, which largely follow the generative modeling paradigms established in conventional deep learning. For autoencoders, FSVAE~\cite{kamata2022fully} employs fully spiking neurons with a Bernoulli latent distribution, while~\cite{feng2024time} introduces a hippocampal time-cell inspired temporal codebook into a spiking VQ-VAE~\cite{van2017neural} to encode temporal structure. For GANs, Spiking-GAN~\cite{kotariya2022spiking} first incorporates SNNs into the adversarial framework via TTFS encoding~\cite{bonilla2022analyzing}, and SGAD~\cite{feng2024spiking} further addresses domain and time-step mismatches through an attention score based decoding strategy. For diffusion models,~\cite{liu2024spiking} integrates an SNN-based VQ-VAE with a fully spiking discrete DDPM~\cite{austin2021structured}, SDDPM~\cite{cao2024spiking} adapts the classical DDPM to a fully spiking architecture, and~\cite{feng2025biologically} enhances transformer-based spiking diffusion via a biologically plausible lateral update mechanism inspired by MoE~\cite{masoudnia2014mixture}. 

\noindent \textbf{Diffusion Acceleration} \; Although diffusion models have achieved remarkable success across a wide range of generative tasks~\cite{ho2020denoising,song2020score,peebles2023scalable}, their iterative denoising process results in high inference latency. Existing acceleration methods include fast sampling, diffusion distillation, and techniques that reduce computation within or across denoising steps. The first develops fast samplers~\cite{lu2025dpm,song2020denoising,zhou2024fast} that reduce the number of denoising steps, although aggressive step reduction often compromises sample quality. For image restoration, I$^3$SB~\cite{wang2025implicit} reduces sampling steps through a non-Markovian diffusion bridge without additional training. The second, diffusion distillation~\cite{hinton2015distilling}, trains a student model to approximate a multi-step teacher with significantly fewer steps. Representative approaches include pixel-space trajectory distillation~\cite{luhman2021knowledge}, Progressive Distillation~\cite{meng2023distillation,salimans2022progressive}, which progressively halves the sampling steps, SFD~\cite{zhou2024simple}, which supervises the complete teacher trajectory with per-step updates, and Consistency Distillation~\cite{song2023consistency}, which enforces temporal consistency across ODE timesteps. The third direction reduces computational redundancy, as exemplified by TSA-SD~\cite{zhen2025token}, which combines token merging and feature caching to accelerate Stable Diffusion.

\section{Method}

\begin{figure}[!htb]
  \centering
  \includegraphics[width = 1.0\textwidth]{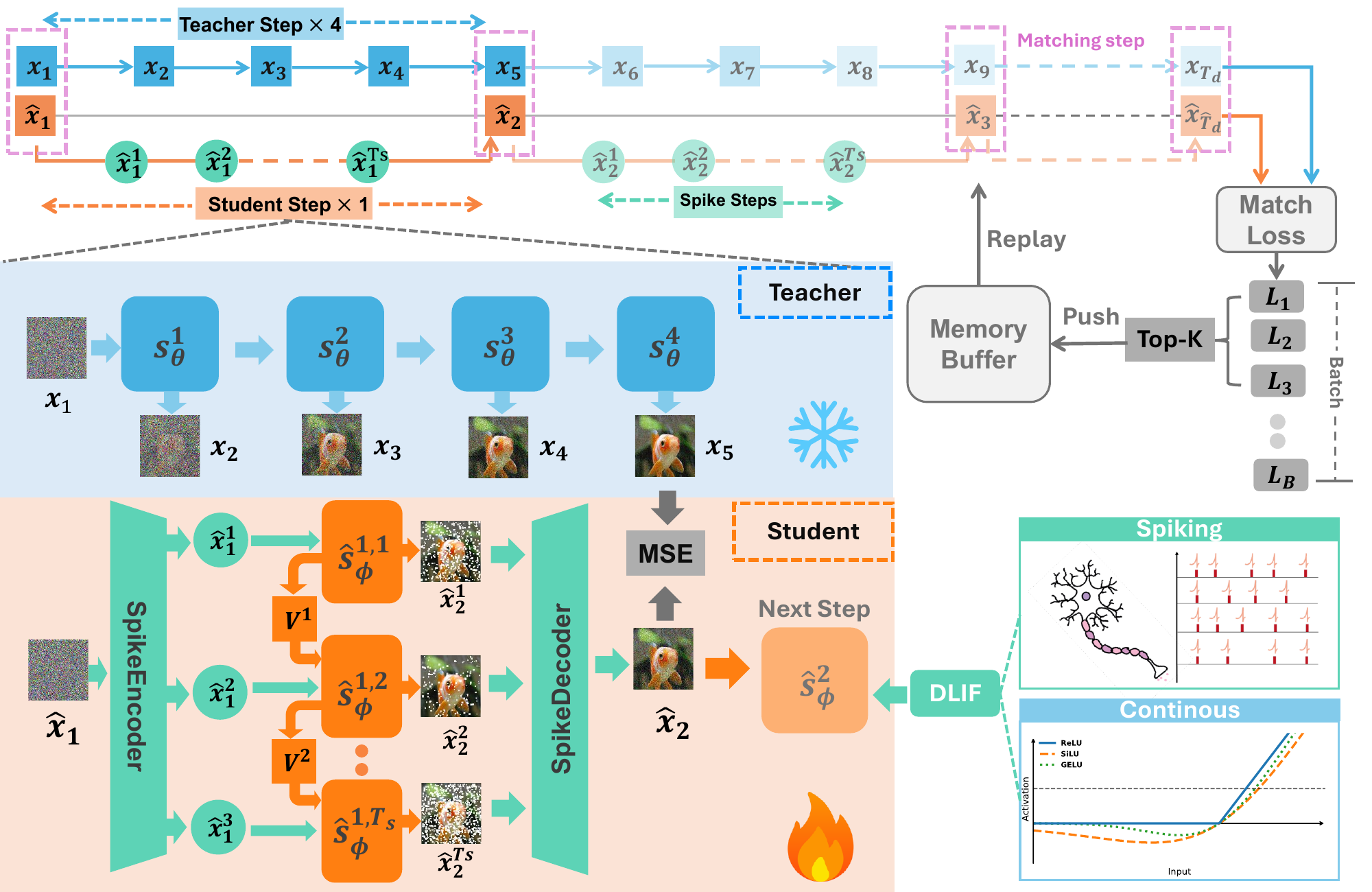}
\caption{Proposed spiking distillation overview. The student $\hat{\mathbf{s}}^{\hat{t}_d}_{\phi}$ with embedded DLIF units learns from the teacher $\mathbf{s}^{i_{\hat{t}_d}}_{\theta}$ at teacher--student matching diffusion step $i_{\hat{t}_d}$. In the example shown in the figure, $\hat{t}_d = 2$ and $i_{\hat{t}_d} = 5$.}
  \label{fig:pipeline}
\end{figure}

In this section, we present the proposed Dual-Compartment Leaky Integrate-and-Fire (DLIF) based spiking diffusion distillation framework and introduce a memory replay mechanism that further enhances its effectiveness.
The background of diffusion distillation and SNNs is provided in Section~\ref{sec:background}.
We define the following notation for the method:
$\mathbf{s}_\theta$ denotes the pretrained teacher score network with $T_d$ reverse diffusion steps, generating trajectory $\tau=\{\mathbf{x}_1,\ldots,\mathbf{x}_{T_d}\}$ from Gaussian noise $\mathbf{x}_1$ via Euler integration of the probability flow ODE.
$\hat{\mathbf{s}}_\phi$ denotes the student score network, producing compressed trajectory $\hat{\tau}=\{\hat{\mathbf{x}}_1,\ldots,\hat{\mathbf{x}}_{\hat{T}_d}\}$.
Each diffusion step $\hat{t}_d$ is internally unfolded into $T_s$ spiking time steps $t_s$, with membrane potential $V$ evolving across them.
We use $\hat{\mathbf{s}}^{\hat{t}_d,t_s}_{\phi}$ to denote the student network at diffusion step $\hat{t}_d$ and spiking step $t_s$.
An overview of the proposed method is illustrated in Fig.~\ref{fig:pipeline}; the full training procedure is provided in the accompanying code repository README.

\subsection{Spiking-Integrated Diffusion Distillation} \label{sec:dlif}
Section~\ref{sec:suppl_diffusion_distillation} reviews diffusion distillation and defines the teacher and student trajectories, while Section~\ref{sec:suppl_spiking_neurons} summarizes the LIF dynamics used by our spiking pathway. Here, we focus on the proposed matched-step objective and DLIF integration.
To achieve the distillation objective, we adopt a progressive gradient descent scheme that aligns the student trajectory with a given teacher trajectory at each student step, following the SFD framework~\cite{zhou2024simple}. 
We first select a total of $\hat{T}_d$ teacher-student matching steps, denoted by $\{i_1, i_2, \ldots, i_{\hat{T}_d}\}$ from teacher trajectory $\tau$, at which the student outputs are aligned with the teacher outputs along the teacher's diffusion trajectory. The initial matching step is fixed at $i_1 = 1$, ensuring that both the teacher and the student start from the identical initial noise realization.
This procedure yields an objective that measures the discrepancy between the teacher trajectory and the learned student trajectory $
\hat{\tau}$:
\begin{equation}
  \mathcal{L}(\hat{\tau},\tau) = \frac{1}{\hat{T}_d} \sum_{\hat{t}_d=1}^{\hat{T}_d} d(\hat{\mathbf{x}}_{\hat{t}_d}, \mathbf{x}_{i_{\hat{t}_d}}),
  \label{eq:objective}
\end{equation}
where $d(\cdot)$ is a distance metric such as mean squared error. This objective serves as the criterion for constructing the memory replay buffer, as described in the following section.

At the outset of the diffusion distillation process, the student network is initialized with the pre-trained weights of the teacher network. 
Based on this observation and the dynamics of LIF, we propose the Dual-Compartment LIF (DLIF) neuron, which unifies discrete spiking dynamics and continuous activations, such as SiLU or GeLU, within a single computational unit, as illustrated in the right part of Fig.~\ref{fig:pipeline}.
Its output at spiking time step $t_s$ is defined as
\begin{equation}
  \texttt{output}
  = \gamma\, S^{t_s} + (1-\gamma)\, f_{\mathrm{act}}(I_x^{t_s}),
  \label{eq:dual_lif}
\end{equation}
where $V^{t_s}$ and $S^{t_s}$ denote the membrane potential and emitted spike at spiking timestep $t_s$, respectively, and $I_x^{t_s}$ denotes the synaptic input. Further details are provided in Section~\ref{sec:suppl_spiking_neurons}.
$f_{\mathrm{act}}(\cdot)$ is a standard activation function and $\gamma\in[0,1]$ controls the balance between the spiking and continuous pathways.
This hybrid formulation allows the model to retain precise continuous information while introducing discrete, quantized spike signals. 

To integrate the DLIF computational unit into diffusion distillation, we instantiate the student score network $\hat{\mathbf{s}}_\phi$ as a DLIF-based model.
As shown in Fig.~\ref{fig:pipeline}, each diffusion step $\hat{t}_d$ is internally unfolded into $t_s=1,\ldots,T_s$ \emph{spiking time steps}, denoted by $\hat{\mathbf{s}}^{\hat{t}_d,t_s}_{\phi}$.
For the activation computation unit in $\hat{\mathbf{s}}_{\phi}$, we adopt Eq.~\ref{eq:dual_lif} to compute its output via two complementary pathways.

The formulation in Eq.~\ref{eq:dual_lif} relies on the sequential and temporal dynamics inherent to SNNs. To interface spiking dynamics with diffusion time, an input $\hat{\mathbf{x}}_{\hat{t}_d}$ at diffusion step $\hat{t}_d$ is encoded into a temporal spike sequence, $\{\hat{\mathbf{x}}_{\hat{t}_d}^1,\ldots,\hat{\mathbf{x}}_{\hat{t}_d}^{T_s}\}= \texttt{SpikeEncoder}(\hat{\mathbf{x}}_{\hat{t}_d})$.
The student score network maintains an internal recurrent state over spiking time $t_s$, as detailed in the accompanying code repository README, and produces a sequence of spike-based outputs that are aggregated by a spike decoder:
\begin{equation}
\begin{aligned}
  \hat{\mathbf{s}}^{\hat{t}_d}_{\phi}(\hat{\mathbf{x}}_{\hat{t}_d})
  &= \texttt{SpikeDecoder}\Big(\\[-2pt]
  &\quad
    \{\texttt{Euler}(\hat{\mathbf{s}}^{\hat{t}_d,t_s}_{\phi}
    (\hat{\mathbf{x}}^{t_s}_{\hat{t}_d}))\}_{t_s=1}^{T_s}
  \Big).
\end{aligned}
\end{equation}
We use $\hat{\mathbf{s}}^{\hat{t}_d}_{\phi}$ to represent the student network at diffusion step $\hat{t}_d$ after spiking decoding, corresponding to the teacher network $\mathbf{s}^{i_{\hat{t}_d}}_{\theta}$ at teacher--student matching diffusion step $i_{\hat{t}_d}$, as depicted in Fig.~\ref{fig:pipeline}. The diffusion time index $\hat{t}_d$ in the above formulation is injected as a shared conditioning signal (e.g., via time embedding) across all spiking steps.
In the following proposition (informal version), we use a linear toy model to demonstrate
the generalization and robustness advantages of DLIF-based models. The formal statement and proof of Proposition~\ref{prop:dlif_generalization} are provided in Appendix~\ref{sec:suppl_theory_proofs}.

\begin{proposition}[Generalization and robustness of DLIF, Informal]
\label{prop:dlif_generalization}
Consider a one-layer linear DLIF model with $L_2$-bounded weights and a bounded Lipschitz trajectory loss. Assume that the mean spike firing rate satisfies $\rho\le1$ and that the feature dimension is $d$. Define $d_{\gamma}=\bigl((1-\gamma)+\gamma\sqrt{\rho}\bigr)^2 d$. Then for $n$ independent samples, with probability at least $1-\delta$, the generalization error of the linear DLIF model is bounded by: 
\[
b_n(d_{\gamma}) =C\sqrt{\frac{d_{\gamma}\log n+\log(1/\delta)}{n}},
\]
where $C$ is independent of $n$. 
Furthermore, if the loss is $L_{\mathrm{DLIF}}$-Lipschitz with respect to an input perturbation of magnitude $\epsilon$, then robustness error is bounded by: $b_n(d_{\gamma})+L_{\mathrm{DLIF}}\epsilon$. 
For the corresponding linear model without DLIF, the generalization error bound becomes $b_n(d)$, obtained by replacing $d_{\gamma}$ with $d$ in $b_n$. Since $d_{\gamma}\le d$, the proposed DLIF model admits a tighter upper bound on the generalization and robustness error.
\end{proposition}

\subsection{Memory Replay For Enhancement of Spiking Diffusion Distillation}
\label{sec:replay}
Inspired by biological memory consolidation, we view the teacher and student as analogous to the hippocampus and neocortex, respectively, and propose an importance-based memory replay mechanism that selectively reuses informative teacher trajectories to improve DLIF-based diffusion distillation.
Specifically, we maintain a memory buffer $\mathcal{M}$ that stores selected teacher trajectories $\tau$, as illustrated in Fig.~\ref{fig:pipeline}.
At each training iteration, a batch of teacher--student trajectory pairs $\{(\tau_i,\hat{\tau}_i)\}_{i=1}^{\mathcal{B}}$ is evaluated using distillation objective $\mathcal{L}(\hat{\tau_i},\tau_i)$ of Eq.~\ref{eq:objective}.
We select the $n_m$ trajectories with the largest discrepancy,
\begin{equation}
  \texttt{Top}_{n_m}\big(\{\mathcal{L}(\hat{\tau}_i,\tau_i)\}_{i=1}^{\mathcal{B}}\big),
  \label{eq:num_select}
\end{equation}
and insert them into the buffer.
During subsequent updates, a fraction $\texttt{pop}_m$ of stored trajectories is replayed to augment the current minibatch.

At equilibrium, the expected buffer size satisfies
\begin{equation}
  |\mathcal{M}| = \frac{n_m}{\texttt{pop}_m},
  \label{eq:num_M}
\end{equation}
which directly controls the replay capacity, as shown in the lower right of Fig.~\ref{fig:pipeline}.
This mechanism biases training toward difficult diffusion regions while avoiding uniform replay of redundant trajectories.

Finally, we relate the replay buffer size to the dataset scale.
Assuming that only a fixed tail fraction of samples is intrinsically difficult to distill, we adopt an $N$-sigma criterion under a Gaussian assumption.
Let $\sigma_N$ denote the probability mass outside the $N$-sigma interval.
Then the equilibrium condition in Eq.~\ref{eq:num_M} can be expressed as
\begin{equation}
  |\mathcal{D}|\,\sigma_N = \frac{n_m}{\texttt{pop}_m},
  \label{eq:num_M_2}
\end{equation}
which adaptively scales memory capacity with the dataset size and focuses replay on the most informative diffusion trajectories. The full training procedure is provided in the accompanying code repository README.
Based on Proposition~\ref{prop:dlif_generalization}, we can obtain the following corollary (informal version). The formal statement and proof of Corollary~\ref{prop:replay_spiking} are provided in Appendix~\ref{sec:suppl_theory_proofs}.

\begin{corollary}[Spiking memory replay, Informal]
\label{prop:replay_spiking}
Under the assumptions of Proposition~\ref{prop:dlif_generalization}, given $m$ independent samples of a fixed
difficult-tail distribution $P_{\mathrm{tail}}$, let $\widehat{h}_{\gamma}$ minimize the
empirical replay buffer risk and $h_{\gamma}^{*}$ minimize the population $P_{\mathrm{tail}}$
risk. Define $b_m(d_{\gamma})=2C\sqrt{(d_{\gamma}\log m+\log(1/\delta))/m}$, where $C$ is
independent of $m$. Let $R_{\mathrm{tail}}(h) =\mathbb{E}_{(z,\tau)\sim P_{\mathrm{tail}}}[\mathcal{L}(h(z),\tau)]$.
Then, with probability at least $1-\delta$,
$R_{\mathrm{tail}}(\widehat{h}_{\gamma})\le
R_{\mathrm{tail}}(h_{\gamma}^{*})+b_m$. Since $d_{\gamma}<d$, DLIF has a smaller finite-buffer penalty than
the dense readout.
\end{corollary}

Note that the above corollary follows from Proposition~\ref{prop:dlif_generalization} and the properties of spiking dynamics. Specifically, replay benefits from the sparsity induced by spike representations, which enhances its ability to exploit samples from the importance distribution. This indicates that the DLIF mechanism and replay are not entirely independent; rather, DLIF can serve as a more replay-friendly underlying information propagation mechanism.

\section{Experiments}

We evaluate the proposed DLIF and memory replay mechanisms through experiments on four image generation benchmarks: CIFAR-10~\cite{krizhevsky2009learning}, FFHQ~\cite{karras2019style}, AFHQv2~\cite{choi2020starganv2}, and ImageNet-64~\cite{deng2009imagenet}. Model architectures and detailed experimental settings are provided in the accompanying code repository.

\subsection{Comparative Evaluation of Generation Quality and Training Efficiency}

\begin{table}[!htb]
\centering
\small
\caption{Generation quality and efficiency on CIFAR-10. Lower is better for FID, NFE, and A100 GPU hours. $^{*}$ denotes reproduced results.}
\label{tab:compare}
\begin{tabular}{@{}lrrrr@{}}
\toprule
Method & NFE $\downarrow$ & $T_s$ & FID $\downarrow$ & GPU Hours $\downarrow$ \\
\midrule
\multicolumn{5}{@{}l}{\textit{Solver}} \\
DDIM~\cite{song2020denoising}          & 10   & 1 & 15.69 & 0 \\
DPM++~\cite{lu2025dpm}                 & 5    & 1 & 24.97 & 0 \\
\midrule
\multicolumn{5}{@{}l}{\textit{Distillation}} \\
PD~\cite{salimans2022progressive}      & 1 & 1 & 9.12 & $\sim$195.1 \\
Guided PD~\cite{meng2023distillation}  & 1 & 1 & 8.34 & $\sim$146.4 \\
CD~\cite{song2023consistency}          & 1 & 1 & 3.55 & $\sim$1156.6 \\
CTM~\cite{kim2023consistency}          & 1 & 1 & $>$5 & $\sim$59.7 \\
\midrule
\multicolumn{5}{@{}l}{\textit{Spiking}} \\
SDDPM~\cite{cao2024spiking}            & 1000 & 8 & 15.45 & $\sim$212.9$^{*}$ \\
FSDDIM~\cite{watanabe2023fully}        & 1000 & 8 & 46.14 & $\sim$152.1$^{*}$ \\
TimeCell~\cite{feng2024time}           & 1 & 4 & 31.24 & $\sim$73$^{*}$ \\
LateralDiT~\cite{feng2025biologically} & 1000 & 4 & 12.81 & $\sim$96.3$^{*}$ \\
\midrule
\multicolumn{5}{@{}l}{\textit{Ours}} \\
DLIF        & 3 & 2 & 6.18  & $\sim$5.3 \\
DLIF+Replay & 2 & 2 & 17.63 & $\sim$4.1 \\
DLIF+Replay & 3 & 2 & 6.08  & $\sim$6.9 \\
DLIF+Replay & 4 & 2 & 5.35  & $\sim$9.6 \\
\bottomrule
\end{tabular}
\end{table}

We compare sampling efficiency, generation quality, and training cost on CIFAR-10 and ImageNet-64. Tables~\ref{tab:compare} and~\ref{tab:compare_imagenet} report NFE, FID, spiking time steps, and A100 GPU training hours.

\begin{table}[!htb]
\centering
\small
\caption{Generation quality and efficiency on ImageNet-64. Lower is better for FID, NFE, and A100 GPU hours. $^{*}$ denotes reproduced results.}
\label{tab:compare_imagenet}
\begin{tabular}{@{}lrrrr@{}}
\toprule
Method & NFE $\downarrow$ & $T_s$ & FID $\downarrow$ & GPU Hours $\downarrow$ \\
\midrule
\multicolumn{5}{@{}l}{\textit{Solver}} \\
DDIM~\cite{song2020denoising}          & 10   & 1 & 16.72 & 0 \\
DPM++~\cite{lu2025dpm}                 & 5    & 1 & 25.49 & 0 \\
\midrule
\multicolumn{5}{@{}l}{\textit{Distillation}} \\
PD~\cite{salimans2022progressive}      & 1 & 1 & 15.39 & $\sim$5533.3 \\
Guided PD~\cite{meng2023distillation}  & 1 & 1 & 22.74 & $\sim$5533.3 \\
CD~\cite{song2023consistency}          & 1 & 1 & 6.2 & $\sim$7867.7 \\
CTM~\cite{kim2023consistency}          & 1 & 1 & 2.06 & $\sim$902.2 \\
\midrule
\multicolumn{5}{@{}l}{\textit{Spiking}} \\
SDDPM~\cite{cao2024spiking}            & 1000 & 4 & 168.48$^{*}$ & $\sim$75.04$^{*}$ \\
FSDDIM~\cite{watanabe2023fully}        & 1000 & 4 & 98.72$^{*}$ & $\sim$120.8$^{*}$ \\
TimeCell~\cite{feng2024time}           & 1 & 2 & 38.94$^{*}$ & $\sim$67$^{*}$ \\
LateralDiT~\cite{feng2025biologically} & 1000 & 2 & 111.43$^{*}$ & $\sim$84.5$^{*}$ \\
\midrule
\multicolumn{5}{@{}l}{\textit{Ours}} \\
DLIF        & 3 & 2 & 14.54 & $\sim$20.3 \\
DLIF+Replay & 2 & 2 & 30.38 & $\sim$12.5 \\
DLIF+Replay & 3 & 2 & 14.23 & $\sim$21.6 \\
DLIF+Replay & 4 & 2 & 11.01 & $\sim$30.6 \\
\bottomrule
\end{tabular}
\end{table}

Solver-based methods avoid training but deteriorate sharply at low NFE: using four NFEs, DLIF+Replay reduces FID by 78.6\% on CIFAR-10 and 56.8\% on ImageNet-64 relative to five-step DPM++. One-step distillation methods can attain strong FID, but at much higher optimization cost. Compared with the least expensive listed distillation baseline, CTM, our model uses $6.2\times$ and $29.5\times$ fewer A100 GPU hours, respectively.
The advantage also holds against spiking generators: our four-step model improves the strongest listed spiking FID from 12.81 to 5.35 on CIFAR-10 and from 38.94 to 11.01 on ImageNet-64 while using fewer GPU hours. Its lower-left placement in Fig.~\ref{fig:compare} therefore reflects a joint improvement in sampling efficiency, training cost, and generation quality rather than optimization of a single metric.
The additional energy cost of spiking computation and the memory overhead of the replay buffer are analyzed in Appendix~\ref{sec:appendix_overhead}, with detailed results in Tables~\ref{tab:energy} and~\ref{tab:replay_memory}.

\FloatBarrier
\subsection{Spiking-Dynamics Analysis}

\begin{figure}[!htb]
  \centering
  \includegraphics[width=1.0\linewidth]{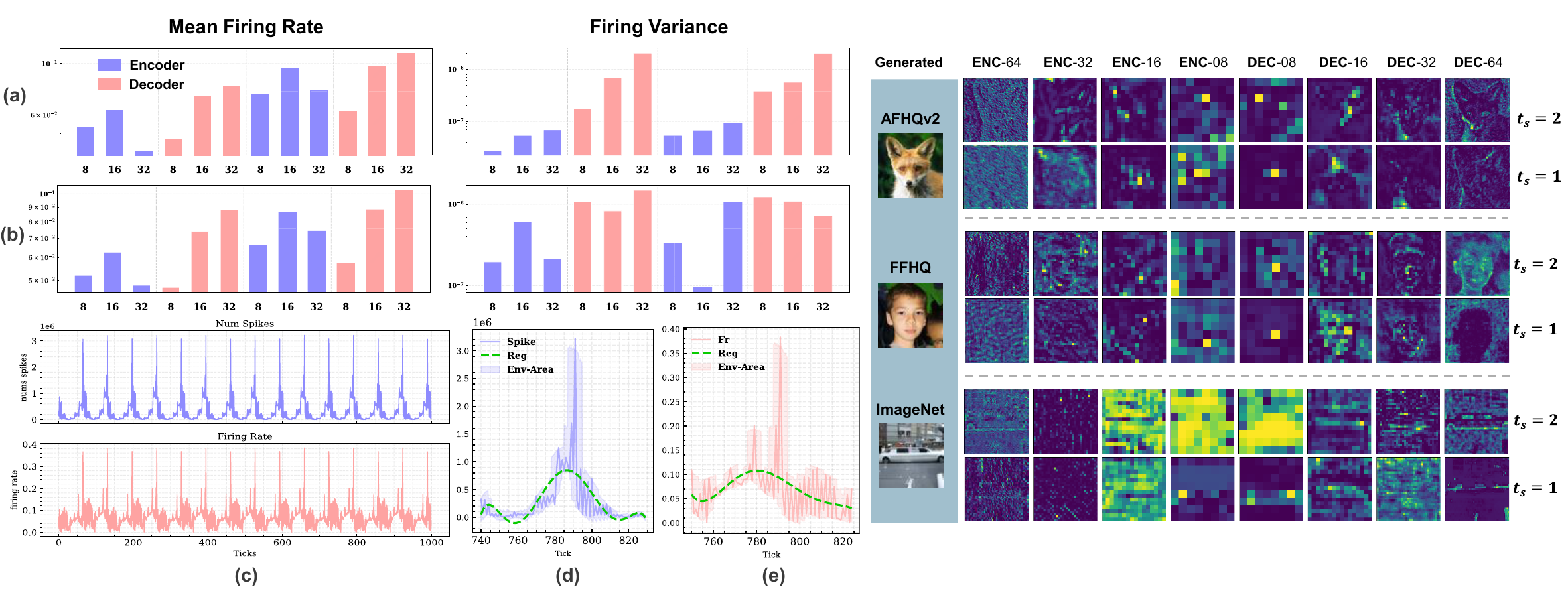}
  \caption{The left side shows DLIF spiking dynamics: (a)--(b) firing statistics across different feature map resolutions; (c)--(e) CIFAR-10 layer-wise firing trajectories (the higher tick, the deeper layer position); The right side shows intermediate features across various datasets and spiking steps.}
  \label{fig:spike_analysis}
\end{figure}

We next investigate whether the discrete DLIF branch is actively utilized rather than bypassed by the continuous pathway. Figure~\ref{fig:spike_analysis} summarizes layer-wise firing statistics, temporal firing dynamics, and intermediate feature activations.

Figures~\ref{fig:spike_analysis}(a)--(b) show that spike activity is highly heterogeneous across network layers. Both the mean firing rate and firing variance are substantially higher in high-resolution feature maps than in low-resolution ones, while decoder layers consistently exhibit firing activity comparable to or stronger than their encoder counterparts. This suggests that spike propagation is adaptively allocated across different stages of the U-Net rather than remaining uniformly sparse. The temporal statistics in Figs.~\ref{fig:spike_analysis}(c)--(e) further reveal structured firing dynamics. Each periodic segment corresponds to one U-Net forward pass, with firing activity following a unimodal trajectory that peaks around the intermediate downsampling blocks. Beyond layer-wise heterogeneity, spike information is also heterogeneous across spiking time steps. As illustrated by the intermediate feature maps on the right of Fig.~\ref{fig:spike_analysis}, different spiking steps encode complementary information: the first spiking step primarily captures coarse semantic structure, whereas the second exhibits stronger activation and progressively refines local details. This consistent layer- and time-dependent organization indicates that the DLIF branch performs structured information processing rather than generating uniform binary noise.

\FloatBarrier
\subsection{Memory-Buffer Analysis}

\begin{figure}[!htb]
  \centering
  \includegraphics[width=0.8\linewidth]{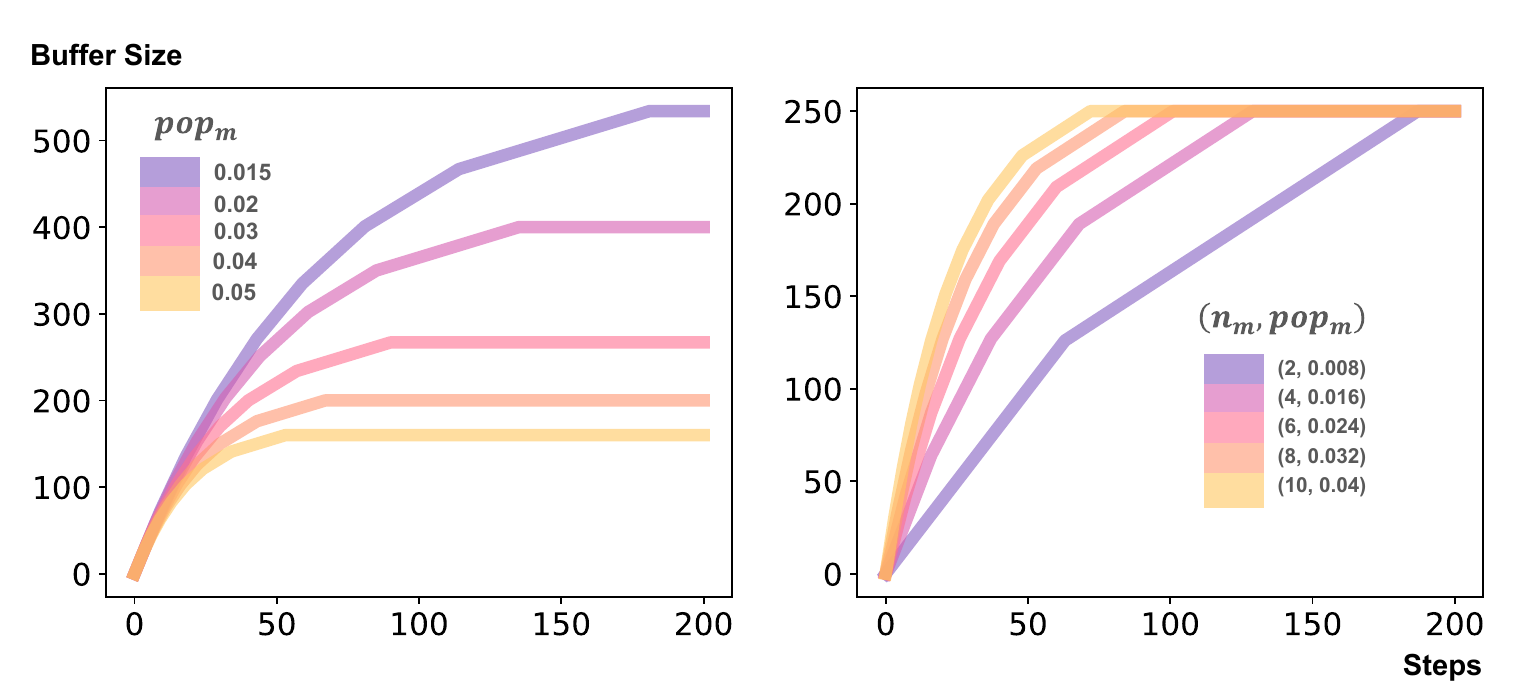}
  \caption{Replay-buffer growth. Left: varying $\texttt{pop}_m$ at fixed $n_m$. Right: jointly varying $n_m$ and $\texttt{pop}_m$ while holding the equilibrium capacity fixed.}
  \label{fig:buffer_fill}
\end{figure}

Figure~\ref{fig:buffer_fill} illustrates the dynamics of replay-buffer growth. At fixed $n_m$, decreasing $\texttt{pop}_m$ admits more trajectories per update, resulting in faster buffer growth and a larger equilibrium capacity. Conversely, when the equilibrium capacity is fixed, increasing $n_m$ accelerates buffer saturation by inserting more high-loss trajectories at each update. Therefore, the replay schedule is jointly determined by $n_m$ and $\texttt{pop}_m$: a large buffer is beneficial only if it becomes sufficiently populated during training.
Table~\ref{tab:memory_buffer_quantile} reports the corresponding parameter sweep. Replay is relatively insensitive to the buffer configuration on CIFAR-10 and FFHQ, where the FID varies only from 6.08 to 6.25 and from 6.77 to 6.81, respectively. AFHQv2 achieves the best performance with the intermediate setting (2-$\sigma$, FID 6.37), suggesting a balance between replay diversity and trajectory turnover. In contrast, ImageNet-64 consistently benefits from more selective replay, with the FID improving from 14.93 to 14.23 as the replay threshold increases. Overall, the optimal replay configuration depends on dataset scale: smaller datasets are robust to a wide range of buffer settings, whereas larger datasets benefit from more aggressive trajectory selection and earlier buffer saturation.

\begin{table}[!htb]
  \centering
\small
  \caption{Memory-buffer sweep configurations and corresponding FID scores.}
  \label{tab:memory_buffer_quantile}
  \begin{tabular}{@{}llccc@{}}
  \toprule
  \textbf{Dataset} & \textbf{Setup} & $\texttt{pop}_m$ & \texttt{quantile} & \textbf{FID} \\ \midrule
  \multirow{3}{*}{CIFAR-10} & \multirow{3}{*}{\makecell[l]{$n_m=8$, batch=128,\\length=60k}} & $4\times10^{-4}$ & 1-$\sigma$ & 6.08 \\
  & & $3\times10^{-2}$ & 2-$\sigma$ & 6.25 \\
  & & $5\times10^{-2}$ & 3-$\sigma$ & 6.08 \\ \midrule
  \multirow{3}{*}{FFHQ} & \multirow{3}{*}{\makecell[l]{$n_m=8$, batch=128,\\length=70k}} & $3\times10^{-4}$ & 1-$\sigma$ & 6.77 \\
  & & $3\times10^{-2}$ & 2-$\sigma$ & 6.81 \\
  & & $4\times10^{-2}$ & 3-$\sigma$ & 6.78 \\ \midrule
  \multirow{3}{*}{AFHQv2} & \multirow{3}{*}{\makecell[l]{$n_m=8$, batch=128,\\length=12.2k}} & $2\times10^{-2}$ & 1-$\sigma$ & 7.01 \\
  & & $1\times10^{-2}$ & 2-$\sigma$ & 6.37 \\
  & & $2.4\times10^{-1}$ & 3-$\sigma$ & 7.30 \\ \midrule
  \multirow{3}{*}{ImageNet-64} & \multirow{3}{*}{\makecell[l]{$n_m=4$, batch=48,\\length=1281k}} & $1\times10^{-5}$ & 1-$\sigma$ & 14.93 \\
  & & $7\times10^{-5}$ & 2-$\sigma$ & 14.53 \\
  & & $1\times10^{-3}$ & 3-$\sigma$ & 14.23 \\ \bottomrule
  \end{tabular}
\end{table}

\FloatBarrier
\subsection{Ablation Studies}

We analyze the contributions of the DLIF neuron, memory replay, sampling budget, and discrete factor. Experimental settings are provided in the accompanying code repository README.

\begin{table}[!htb]
\centering
\small
\caption{Component ablation measured by FID. The spike and replay columns indicate whether the corresponding mechanism is enabled. Lower is better.}
\label{tab:replay}
\setlength{\tabcolsep}{10pt}
\renewcommand{\arraystretch}{1.0}
\begin{tabular}{lcccc}
\toprule
\textbf{Dataset} & \textbf{Neuron} & \textbf{Spike} & \textbf{Replay} & \textbf{FID} \\
\midrule

\multirow{3}{*}{CIFAR-10}
  & \texttt{DLIF} & \ding{51} & \ding{51} & 6.08 \\
  & \texttt{DLIF} & \ding{51} & \ding{55} & 6.18 \\
  & \texttt{SiLU}  & \ding{55} & \ding{55} & 6.53 \\
\midrule

\multirow{3}{*}{FFHQ}
  & \texttt{DLIF} & \ding{51} & \ding{51} & 6.77 \\
  & \texttt{DLIF} & \ding{51} & \ding{55} & 7.12 \\
  & \texttt{SiLU}  & \ding{55} & \ding{55} & 7.40 \\
\midrule

\multirow{3}{*}{AFHQv2}
  & \texttt{DLIF} & \ding{51} & \ding{51} & 6.37 \\
  & \texttt{DLIF} & \ding{51} & \ding{55} & 6.73 \\
  & \texttt{SiLU}  & \ding{55} & \ding{55} & 7.39 \\
\midrule

\multirow{3}{*}{ImageNet-64}
  & \texttt{DLIF} & \ding{51} & \ding{51} & 14.23 \\
  & \texttt{DLIF} & \ding{51} & \ding{55} & 14.54 \\
  & \texttt{SiLU}  & \ding{55} & \ding{55} & 20.22 \\
\bottomrule
\end{tabular}
\end{table}

\noindent\textbf{Component contributions.}
Table~\ref{tab:replay} reports a consistent improvement from both proposed components. Replacing the SiLU activation with DLIF reduces the FID from 6.53 to 6.18 on CIFAR-10, 7.40 to 7.12 on FFHQ, 7.39 to 6.73 on AFHQv2, and 20.22 to 14.54 on ImageNet-64. The improvement becomes larger on more challenging datasets, reaching a relative reduction of 28.1\% on ImageNet-64. Applying memory replay further improves every DLIF model, reducing the FID by an additional 0.10, 0.35, 0.36, and 0.31, respectively. These results indicate that DLIF and replay provide complementary gains across all datasets.
To assess whether the DLIF gains can also be achieved with conventional regularization, we compare against weight decay, dropout, and $L_1$ regularization in Appendix~\ref{sec:appendix_regularization}. Table~\ref{tab:regularization_comparison} shows that DLIF achieves the lowest FID across all four datasets.

\begin{figure}[!htb]
  \centering
  \includegraphics[width=0.8\linewidth]{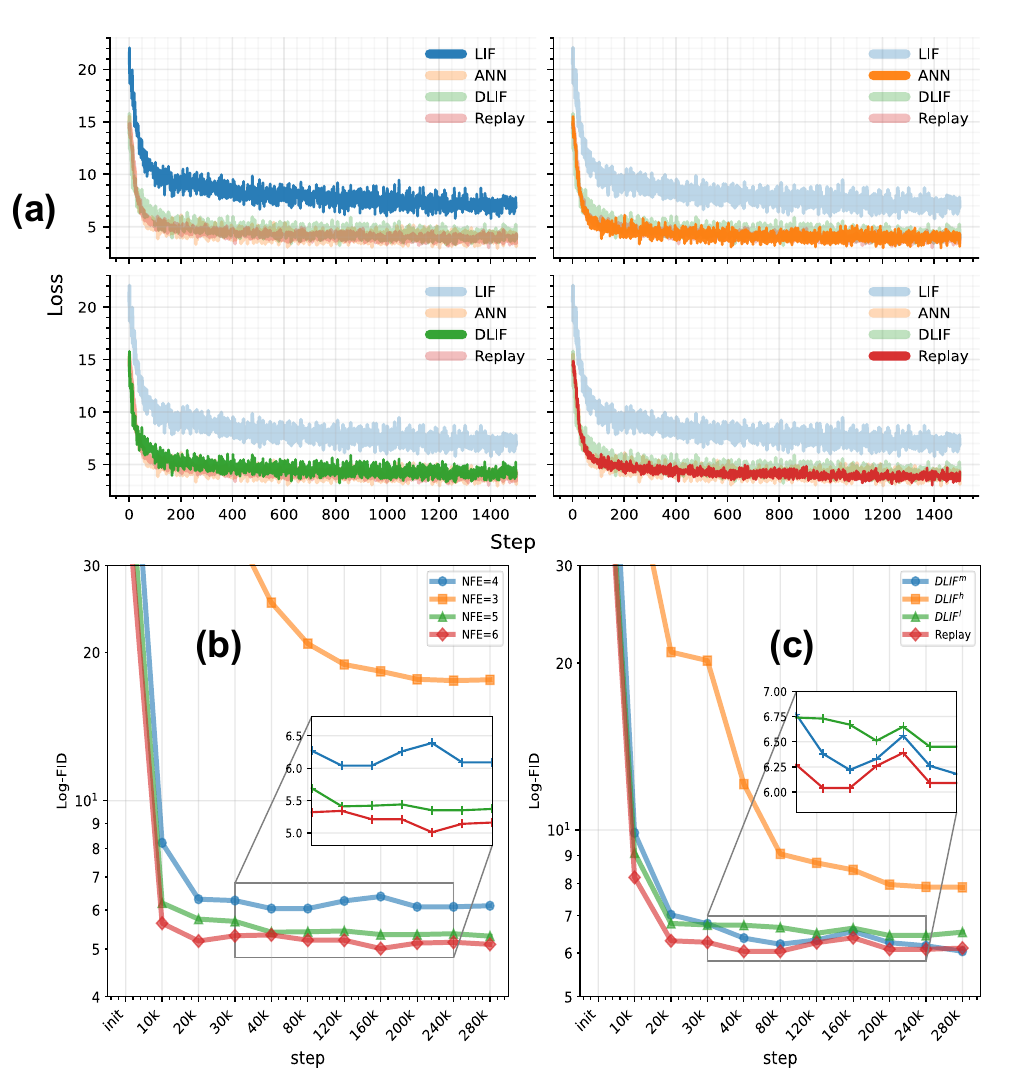}
  \caption{Training-time ablations. (a) Distillation MSE for LIF, ANN, DLIF, and DLIF+Replay. (b) FID under different NFEs. (c) FID under low, medium, and high DLIF discrete factors, with replay applied to the medium setting.}
  \label{fig:fid_curve}
\end{figure}

\noindent\textbf{Optimization behavior.}
Figure~\ref{fig:fid_curve}(a) compares the optimization dynamics. The pure LIF model exhibits the highest distillation MSE throughout training, whereas DLIF substantially reduces the gap to the ANN baseline. Memory replay further lowers both the training loss and its variance, leading to faster and more stable convergence. Although the ANN baseline attains a slightly lower MSE than DLIF, DLIF consistently achieves better FID, suggesting that lower trajectory reconstruction error does not necessarily translate into better generation quality.

\noindent\textbf{Sampling budget.}
Figure~\ref{fig:fid_curve}(b) evaluates different sampling budgets. As expected, increasing the number of function evaluations (NFEs) consistently improves sample quality by providing more accurate denoising trajectories. The qualitative comparisons in Appendix~\ref{sec:appendix_nfe_samples} show the same trend, particularly on ImageNet-64. Nevertheless, Table~\ref{tab:compare} demonstrates that the four-step model already achieves a favorable trade-off between generation quality and computational cost.

\noindent\textbf{Discrete factor.}
Figure~\ref{fig:fid_curve}(c) studies the discrete factor $\gamma$ in DLIF. A moderate value achieves the best performance, while both excessively large and excessively small values degrade FID. This suggests that balancing continuous and discrete information propagation is important for diffusion distillation. Applying memory replay to the best-performing setting further accelerates convergence and achieves the lowest final FID.

\begin{table}[!htb]
\centering
\small
\caption{Perturbation robustness measured by FID before $\rightarrow$ after corruption. Lower is better.}
\label{tab:noise_robustness}
\begin{tabular}{llcc}
\toprule
Dataset & Model & Weight noise & Activation noise \\
\midrule

\multirow{2}{*}{CIFAR-10}
& SiLU & $6.53 \rightarrow 18.39$ & $6.53 \rightarrow 26.98$ \\
& DLIF & $6.18 \rightarrow 15.96$ & $6.18 \rightarrow 16.33$ \\
\midrule

\multirow{2}{*}{FFHQ}
& SiLU & $7.40 \rightarrow 10.72$ & $7.40 \rightarrow 27.75$ \\
& DLIF & $7.12 \rightarrow 10.44$ & $7.12 \rightarrow 18.85$ \\
\midrule

\multirow{2}{*}{AFHQv2}
& SiLU & $7.39 \rightarrow 11.67$ & $7.39 \rightarrow 16.50$ \\
& DLIF & $6.73 \rightarrow 10.98$ & $6.73 \rightarrow 12.60$ \\
\midrule

\multirow{2}{*}{ImageNet-64}
& SiLU & $20.22 \rightarrow 28.07$ & $20.22 \rightarrow 26.28$ \\
& DLIF & $14.54 \rightarrow 21.90$ & $14.54 \rightarrow 19.26$ \\
\bottomrule
\end{tabular}
\end{table}

\noindent\textbf{Robustness to perturbations.}
We evaluate robustness by perturbing trained SiLU and DLIF students with weight and activation noise. The weight-noise scale is 0.1 for all datasets; the activation-noise scale is 0.01 on CIFAR-10 and 0.05 on the other datasets. As shown in Table~\ref{tab:noise_robustness}, DLIF consistently achieves lower corrupted FID under both perturbation types across all datasets. Under weight perturbations, DLIF always exhibits smaller performance degradation than SiLU. The advantage is more pronounced under activation perturbations, reducing the FID increase by 50.4\% on CIFAR-10, 42.4\% on FFHQ, 35.6\% on AFHQv2, and 22.1\% on ImageNet-64. These results demonstrate that DLIF improves robustness to parameter and activation perturbations, consistent with the theoretical analysis in Proposition~\ref{prop:dlif_generalization}.

\section{Conclusion}
We presented a biologically inspired framework for diffusion distillation that integrates spiking neural dynamics with memory consolidation principles. Specifically, the proposed DLIF neuron introduces hybrid spiking-continuous representations that exploit event-driven sparsity as an inductive bias for knowledge distillation. Building on the analogy between diffusion distillation and memory replay, we further propose an importance-based replay buffer that prioritizes informative teacher trajectories. From a theoretical perspective, we show that DLIF provides stronger generalization and robustness guarantees than conventional ANN models, while also explaining how its spiking properties enhance replay at the macroscopic level. From an experimental perspective, extensive results demonstrate that DLIF and memory replay provide complementary benefits, achieving a superior trade-off among generation quality, sampling efficiency, and training cost. We hope our findings inspire further exploration of neuroscience-inspired principles for efficient generative modeling and promote the integration of spiking computation into large-scale diffusion systems.

\FloatBarrier
\section*{Acknowledgements}
This work was supported by the National Natural Science Foundation of China (Grant Nos. 62576341, 32441109, and 32571284) and the Beijing Natural Science Foundation (Grant No. 4252052).

\section*{CRediT authorship contribution statement}
\textbf{Linghao Feng:} Conceptualization, Writing -- original draft, Software, Validation, Formal analysis.
\textbf{Yinqian Sun:} Supervision, Writing -- review \& editing.
\textbf{Qian Zhang:} Supervision, Project administration.
\textbf{FeiFei Zhao:} Supervision, Project administration.
\textbf{Yi Zeng:} Supervision, Funding acquisition.

\section*{Declaration of generative AI and AI-assisted technologies in the manuscript preparation process}
During manuscript preparation, the authors used Codex for language editing; the tool was not used to design the algorithms or models.

\appendix
\renewcommand{\thefigure}{\Alph{section}.\arabic{figure}}
\renewcommand{\thetable}{\Alph{section}.\arabic{table}}
\renewcommand{\theequation}{\Alph{section}.\arabic{equation}}
\renewcommand{\theHequation}{appendix.\Alph{section}.\arabic{equation}}
\renewcommand{\theHfigure}{appendix.\Alph{section}.\arabic{figure}}
\renewcommand{\theHtable}{appendix.\Alph{section}.\arabic{table}}
\setcounter{figure}{0}
\setcounter{table}{0}
\setcounter{equation}{0}
\setcounter{algorithm}{0}
\FloatBarrier
\section{Additional Results}
\label{sec:appendix_results}

\subsection{Samples under Different NFEs}
\label{sec:appendix_nfe_samples}
\begin{figure}[!htb]
  \centering
  \includegraphics[width = 1.0\linewidth]{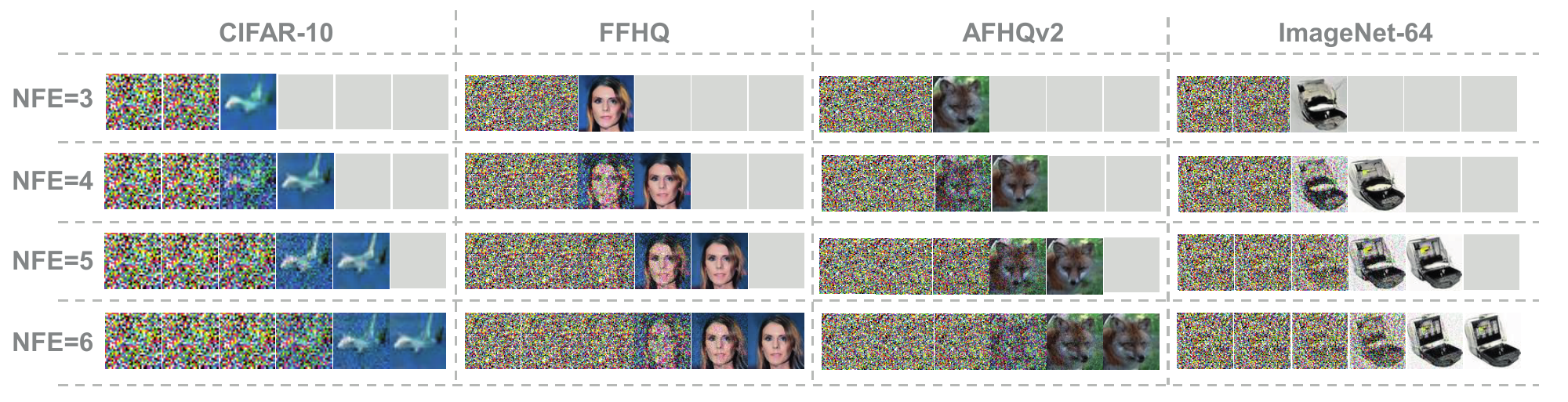}
  \caption{Student generation trajectories for different NFE.}
  \label{fig:nfe_samples}
\end{figure}

We provide qualitative comparisons for various NFEs in Fig.~\ref{fig:nfe_samples}: at NFE\,=\,3, outputs remain visually close to noise due to insufficient iterative refinement, whereas NFE\,=\,6 produces smooth denoising trajectories and well-structured images. This trade-off is especially pronounced on complex datasets like ImageNet-$64{\times}64$, underscoring the importance of balancing NFE reduction against quality preservation.

\subsection{Energy Analysis and Replay Buffer Memory Overhead}
\label{sec:appendix_overhead}
\begin{table}[!htb]
\centering
\caption{(Firing rate / additional spiking energy percent) for different $\gamma$.}
\begin{tabular}{c|ccc}
\toprule
\multirow{2}{*}{$\gamma$}
& \multicolumn{3}{c}{Encoder} \\
\cmidrule(lr){2-4}
& enc\_8$\times$8 & enc\_16$\times$16 & enc\_32$\times$32
\\
\midrule
0.0001
& 0.0638 / 3.75\%
& 0.0791 / 4.64\%
& 0.0596 / 3.50\% \\
0.01
& 0.0638 / 3.74\%
& 0.0790 / 4.64\%
& 0.0596 / 3.50\% \\
0.15
& 0.0625 / 3.67\%
& 0.0775 / 4.55\%
& 0.0593 / 3.48\% \\
0.50
& 0.0591 / 3.47\%
& 0.0744 / 4.37\%
& 0.0612 / 3.59\% \\
\bottomrule
\end{tabular}

\vspace{2pt}
\begin{tabular}{c|ccc}
\toprule
\multirow{2}{*}{$\gamma$}
& \multicolumn{3}{c}{Decoder} \\
\cmidrule(lr){2-4}
& dec\_8$\times$8 & dec\_16$\times$16 & dec\_32$\times$32 \\
\midrule
0.0001
& 0.0552 / 3.24\%
& 0.0857 / 5.03\%
& 0.0954 / 5.60\% \\
0.01
& 0.0552 / 3.24\%
& 0.0856 / 5.02\%
& 0.0953 / 5.60\% \\
0.15
& 0.0541 / 3.18\%
& 0.0841 / 4.94\%
& 0.0945 / 5.55\% \\
0.50
& 0.0522 / 3.06\%
& 0.0811 / 4.76\%
& 0.0957 / 5.61\% \\
\bottomrule
\end{tabular}
\label{tab:energy}
\end{table}

Table~\ref{tab:energy} analyzes the extra energy incurred by spike information
across model components and $\gamma$ values on CIFAR-10. The overhead is
small.

\begin{table}[!htb]
\centering
\small
\caption{Memory overhead of the replay buffer under different buffer sizes.}
\label{tab:replay_memory}
\begin{tabular}{@{}lcccc@{}}
\toprule
\textbf{Dataset} &
\makecell{GPU memory\\(MB)} &
\makecell{Buffer\\size} &
\makecell{Replay memory\\(MB)} &
\textbf{FID} \\
\midrule

\multirow{3}{*}{CIFAR-10}
& $16200\times4$ & 20,000 & 58.60  $(0.09\%)$ & \textbf{6.08} \\
& $16200\times4$ & 267    & 0.78   $(\approx 0)$ & 6.25 \\
& $16200\times4$ & 160    & 0.47   $(\approx 0)$ & \textbf{6.08} \\
\midrule

\multirow{3}{*}{ImageNet-64}
& $33420\times4$ & 400,000 & 4688.00 $(3.5\%)$  & 14.93 \\
& $33420\times4$ & 57,142  & 670.00  $(0.5\%)$  & 14.53 \\
& $33420\times4$ & 4,000   & 47.00   $(0.04\%)$ & \textbf{14.23} \\
\bottomrule
\end{tabular}
\end{table}

Table~\ref{tab:replay_memory} reports the theoretical GPU-memory increase at
equilibrium. Replay memory is small relative to training memory.

\subsection{Comparison with conventional regularization methods}
\label{sec:appendix_regularization}
To determine whether the gains from DLIF can be reproduced by standard regularization, we compare it with weight decay, dropout, and $L_1$ regularization under the same benchmark setting. Table~\ref{tab:regularization_comparison} shows that DLIF achieves the lowest FID on every dataset. Relative to the best conventional regularizer, DLIF reduces FID from $6.53$ to $6.18$ on CIFAR-10, from $7.43$ to $7.12$ on FFHQ, from $7.50$ to $6.73$ on AFHQv2, and from $20.288$ to $14.54$ on ImageNet-64, corresponding to improvements of approximately $5.4\%$, $4.2\%$, $10.3\%$, and $28.3\%$, respectively. The consistent advantage, especially on the more complex ImageNet-64 benchmark, suggests that DLIF provides an architectural inductive bias beyond what conventional parameter penalties or stochastic feature suppression achieve alone.

\begin{table}[!htb]
\centering
\caption{FID comparison with conventional regularization methods.}
\label{tab:regularization_comparison}
\begin{tabular}{@{}lcccc@{}}
\toprule
Dataset & Weight decay & Dropout & $L_1$ reg. & DLIF \\
\midrule
CIFAR-10   & 6.53   & 6.53   & 6.54   & \textbf{6.18}  \\
FFHQ       & 7.44   & 12.89  & 7.43   & \textbf{7.12}  \\
AFHQv2     & 7.52   & 7.62   & 7.50   & \textbf{6.73}  \\
ImageNet-64 & 20.524 & 20.288 & 20.681 & \textbf{14.54} \\
\bottomrule
\end{tabular}
\end{table}

\setcounter{figure}{0}
\setcounter{table}{0}
\setcounter{equation}{0}
\setcounter{algorithm}{0}
\FloatBarrier
\section{Formal Statements and Proofs of Theoretical Results}
\label{sec:suppl_theory_proofs}
\setcounter{proposition}{0}
\renewcommand{\theHproposition}{appendix.\arabic{proposition}}

This section gives the formal versions of Proposition~1 and Corollary~2
from the main paper and proves them. The analysis concerns a simplified
one-layer DLIF readout rather than the full recurrent diffusion student.
The input feature is $z\in[-1,1]^d$, where $d$ is the nominal feature
dimension; $\gamma\in[0,1]$ mixes the continuous and spiking branches;
and $w_c,w_s$ are their readout weights, bounded in Euclidean norm by
$W$. At spiking step $t_s$, $S^{t_s}(z)$ denotes the spike feature, and
$\mu_S(z)$ is its mean over $T_s$ spiking steps and any spike
randomness. The firing-rate parameter $\rho\in(0,1]$ bounds the support
of this mean feature by $\rho d$ coordinates.

A target diffusion trajectory is denoted by $\tau$, and
$\mathcal{L}(h(z),\tau)$ is the trajectory loss of a readout $h$.
The ordinary sample size is $n$, the replay-buffer size is $m$, and
$\delta$ is the failure probability. For robustness, $\epsilon$ is the
$\ell_2$ perturbation radius and $L_{\mathrm{DLIF}}$ is the input
Lipschitz constant. In the replay result, $P_{\mathrm{tail}}$ is a fixed
distribution of difficult feature--trajectory pairs,
$\widehat{h}_{\gamma}$ is its replay empirical-risk minimizer, and
$h_{\gamma}^{*}$ is the corresponding population-risk minimizer.

\subsection{Formal Statement and Proof of Proposition 1}

\begin{proposition}[Generalization and robustness of DLIF]
\label{prop:dlif_generalization_formal}
Consider the simplified one-layer DLIF readout class
\begin{equation}
\begin{aligned}
  h_{\gamma}(z)
  &=
  (1-\gamma)\langle w_c,z\rangle
  +\gamma\langle w_s,\mu_S(z)\rangle,\\
  \mu_S(z)
  &=
  \mathbb{E}_S\!\left[
    T_s^{-1}\sum_{t_s=1}^{T_s}S^{t_s}(z)
  \right].
\end{aligned}
  \label{eq:dlif_toy_model}
\end{equation}
where $z\in[-1,1]^d$, $\|w_c\|_2,\|w_s\|_2\le W$, and the
mean-decoded spike feature is supported on at most $\rho d$ coordinates
for a firing rate $\rho\in(0,1]$. Assume that the trajectory loss
$\mathcal{L}$ is bounded and Lipschitz in its prediction argument. For
$n$ independent feature--trajectory pairs $\{(z_i,\tau_i)\}_{i=1}^n$,
define
\begin{equation}
\begin{aligned}
  R_{\mathrm{dlif}}(h)
  &=
  \mathbb{E}_{(z,\tau)}[\mathcal{L}(h(z),\tau)],
  \\
  \widehat{R}_{\mathrm{dlif}}(h)
  &=
  \frac{1}{n}\sum_{i=1}^{n}\mathcal{L}(h(z_i),\tau_i).
\end{aligned}
\end{equation}
Then, for $n\ge2$, with probability at least $1-\delta$, uniformly over
the class,
\begin{equation}
\begin{aligned}
  \left|
  R_{\mathrm{dlif}}(h)
  -
  \widehat{R}_{\mathrm{dlif}}(h)
  \right|
  &\le
  C\sqrt{
    \frac{d_{\gamma}\log n+\log(1/\delta)}{n}
  },\\
  d_{\gamma}
  &=
  \big((1-\gamma)+\gamma\sqrt{\rho}\big)^2d,
\end{aligned}
  \label{eq:branch_gen_bounds}
\end{equation}
where $C$ is independent of $n$. Moreover, suppose the decoded toy loss
is $L_{\mathrm{DLIF}}$-Lipschitz with respect to perturbations of its
input, and define
\begin{equation}
  R_{\epsilon,\mathrm{dlif}}(h)
  =
  \mathbb{E}_{(z,\tau)}\!\left[
    \sup_{\|\Delta\|_2\le\epsilon}
    \mathcal{L}(h(z+\Delta),\tau)
  \right].
\end{equation}
Then
\begin{equation}
\begin{aligned}
  \left|
  R_{\epsilon,\mathrm{dlif}}(h)
  -
  \widehat{R}_{\mathrm{dlif}}(h)
  \right|
  &\le
  C\sqrt{
    \frac{d_{\gamma}\log n+\log(1/\delta)}{n}
  }\\
  &\quad +L_{\mathrm{DLIF}}\epsilon.
\end{aligned}
  \label{eq:dlif_robust_bound}
\end{equation}
\end{proposition}

\begin{proof}
Let $\mathcal{H}_{\mathrm{cont}}$ and
$\mathcal{H}_{\mathrm{spike}}$ denote, respectively, the continuous
and mean-decoded spike branches in the one-layer model. Let
$\{\sigma_i\}_{i=1}^{n}$ be independent Rademacher variables. For a
fixed sample $\{z_i\}_{i=1}^{n}$, the empirical complexity of the dense
branch satisfies
\begin{align}
  \mathfrak{R}_n(\mathcal{H}_{\mathrm{cont}})
  &=
  \mathbb{E}_{\sigma}\!\left[
    \sup_{\|w_c\|_2\le W}
    \frac{1}{n}\sum_{i=1}^{n}
    \sigma_i\langle w_c,z_i\rangle
  \right] \notag\\
  &=
  \frac{W}{n}\mathbb{E}_{\sigma}\!\left\|
    \sum_{i=1}^{n}\sigma_i z_i
  \right\|_2 \notag\\
  &\le
  \frac{W}{n}\sqrt{\sum_{i=1}^{n}\|z_i\|_2^2}
  \le
  W\sqrt{\frac{d}{n}}.
  \label{eq:suppl_dense_complexity}
\end{align}
The first inequality follows from Jensen's inequality and
$\mathbb{E}_{\sigma}[\sigma_i\sigma_j]=0$ for $i\ne j$. Because the
mean-decoded spike feature is supported on at most $\rho d$
coordinates, the same argument gives
\begin{equation}
  \mathfrak{R}_n(\mathcal{H}_{\mathrm{spike}})
  \le
  W\sqrt{\frac{\rho d}{n}}.
  \label{eq:suppl_spike_complexity}
\end{equation}

Let $\mathcal{H}_{\gamma}$ be the class obtained by mixing these two
branches with nonnegative weights $1-\gamma$ and $\gamma$. Subadditivity
and positive homogeneity of empirical Rademacher complexity imply
\begin{align}
  \mathfrak{R}_n(\mathcal{H}_{\gamma})
  &\le
  (1-\gamma)\mathfrak{R}_n(\mathcal{H}_{\mathrm{cont}})
  +
  \gamma\mathfrak{R}_n(\mathcal{H}_{\mathrm{spike}}) \notag\\
  &\le
  W\big((1-\gamma)+\gamma\sqrt{\rho}\big)
  \sqrt{\frac{d}{n}}
  =
  W\sqrt{\frac{d_{\gamma}}{n}},
  \label{eq:suppl_mixture_complexity}
\end{align}
where
$d_{\gamma}=\big((1-\gamma)+\gamma\sqrt{\rho}\big)^2d$.

To transfer this predictor-class bound to the loss class, define
\begin{equation}
  \mathcal{G}_{\gamma}
  =
  \left\{
    (z,\tau)\mapsto\mathcal{L}(h(z),\tau)
    : h\in\mathcal{H}_{\gamma}
  \right\}.
\end{equation}
For each sample, set
$\psi_i(u)=\mathcal{L}(u,\tau_i)-\mathcal{L}(0,\tau_i)$.
Then $\psi_i(0)=0$, and Lipschitz continuity of the loss gives
$|\psi_i(u)-\psi_i(v)|\le L_{\mathcal{L}}|u-v|$. The scalar
contraction inequality therefore yields
\begin{equation}
  \mathfrak{R}_n(\mathcal{G}_{\gamma})
  \le
  L_{\mathcal{L}}\mathfrak{R}_n(\mathcal{H}_{\gamma})
  \le
  L_{\mathcal{L}}W\sqrt{\frac{d_{\gamma}}{n}}.
  \label{eq:suppl_loss_complexity}
\end{equation}
If the loss takes values in $[0,B]$, the standard bounded-loss uniform
convergence inequality gives, with probability at least $1-\delta$,
\begin{align}
  \sup_{h\in\mathcal{H}_{\gamma}}
  \left|R_{\mathrm{dlif}}(h)-
  \widehat{R}_{\mathrm{dlif}}(h)\right|
  &\le
  2\mathfrak{R}_n(\mathcal{G}_{\gamma}) \notag\\
  &\quad+B\sqrt{\frac{\log(2/\delta)}{2n}} \notag\\
  &\le
  2L_{\mathcal{L}}W\sqrt{\frac{d_{\gamma}}{n}} \notag\\
  &\quad+B\sqrt{\frac{\log(2/\delta)}{2n}}.
  \label{eq:suppl_uniform_convergence}
\end{align}
Absorbing $L_{\mathcal{L}}$, $W$, and $B$ into a constant $C$ and
using the looser conventional $\log n$ form gives the generalization
term stated in Proposition~1.

Finally, Lipschitz continuity of the decoded toy loss with respect to
input perturbations implies, pointwise,
\begin{equation}
  \sup_{\|\Delta\|_2\le\epsilon}
  \mathcal{L}(h(z+\Delta),\tau)
  \le
  \mathcal{L}(h(z),\tau)+L_{\mathrm{DLIF}}\epsilon.
\end{equation}
Because the supremum includes $\Delta=0$, combining this inequality
with Eq.~\ref{eq:suppl_uniform_convergence} proves the robust-risk
bound in Proposition~1.
\end{proof}

\subsection{Formal Statement and Proof of Corollary 2}

\begin{corollary}[Spiking memory replay]
\label{prop:replay_spiking_formal}
Consider the one-layer DLIF class $\mathcal{H}_{\gamma}$ from
Proposition~\ref{prop:dlif_generalization_formal}. Let $P_{\mathrm{tail}}$ be
a fixed difficult-tail distribution over feature--trajectory pairs
$(z,\tau)$ with high distillation discrepancy, and idealize the replay
buffer as
\begin{equation}
  \mathcal{M}=\{(z_i,\tau_i)\}_{i=1}^{m},
  \qquad m=|\mathcal{M}|,
\end{equation}
where the pairs are sampled independently from $P_{\mathrm{tail}}$.
For $h\in\mathcal{H}_{\gamma}$, define
\begin{equation}
\begin{aligned}
  R_{\mathrm{tail}}(h)
  &=
  \mathbb{E}_{(z,\tau)\sim P_{\mathrm{tail}}}
  [\mathcal{L}(h(z),\tau)],
  \\
  \widehat{R}_{\mathcal{M}}(h)
  &=
  \frac{1}{m}\sum_{i=1}^{m}\mathcal{L}(h(z_i),\tau_i).
\end{aligned}
  \label{eq:replay_buffer_risk}
\end{equation}
Let $\widehat{h}_{\gamma}$ minimize
$\widehat{R}_{\mathcal{M}}$ over $\mathcal{H}_{\gamma}$, and let
$h_{\gamma}^{*}$ minimize $R_{\mathrm{tail}}$ over the same class.
Then, with probability at least $1-\delta$,
\begin{equation}
\begin{aligned}
  R_{\mathrm{tail}}(\widehat{h}_{\gamma})
  &\le
  R_{\mathrm{tail}}(h_{\gamma}^{*})
  +
  2C\sqrt{
    \frac{d_{\gamma}\log m+\log(1/\delta)}{m}
  },\\
  d_{\gamma}
  &=
  \big((1-\gamma)+\gamma\sqrt{\rho}\big)^2d.
\end{aligned}
  \label{eq:replay_gen_bound}
\end{equation}
In particular, if $\gamma>0$ and $\rho<1$, then $d_{\gamma}<d$.
Under this idealized setting, the replay-buffer overfitting penalty is
therefore smaller for DLIF than for a purely dense readout of the same
nominal dimension.
\end{corollary}

\begin{proof}
Apply the uniform-convergence argument above to the fixed distribution
$P_{\mathrm{tail}}$ and the $m$ independent samples in
$\mathcal{M}$. With probability at least $1-\delta$,
\begin{equation}
\begin{aligned}
  \sup_{h\in\mathcal{H}_{\gamma}}
  \left|
    R_{\mathrm{tail}}(h)-\widehat{R}_{\mathcal{M}}(h)
  \right|
  &\le
  \epsilon_{\gamma},\\
  \epsilon_{\gamma}
  &=
  C\sqrt{
    \frac{d_{\gamma}\log m+\log(1/\delta)}{m}
  }.
\end{aligned}
  \label{eq:suppl_replay_uniform}
\end{equation}
On this event, the empirical-risk-minimizing property of
$\widehat{h}_{\gamma}$ gives
\begin{align}
  R_{\mathrm{tail}}(\widehat{h}_{\gamma})
  &\le
  \widehat{R}_{\mathcal{M}}(\widehat{h}_{\gamma})
  +\epsilon_{\gamma} \notag\\
  &\le
  \widehat{R}_{\mathcal{M}}(h_{\gamma}^{*})
  +\epsilon_{\gamma} \notag\\
  &\le
  R_{\mathrm{tail}}(h_{\gamma}^{*})
  +2\epsilon_{\gamma}.
  \label{eq:suppl_replay_erm}
\end{align}
This is the bound in Corollary~2. Moreover, if $\gamma>0$ and
$\rho<1$, then
$((1-\gamma)+\gamma\sqrt{\rho})^2<1$, so $d_{\gamma}<d$ and the
finite-buffer complexity penalty is smaller than that of the
corresponding dense readout.
\end{proof}

\bibliographystyle{unsrtnat}
\bibliography{references}

\end{document}